\documentclass[final]{nesy2026} 

\usepackage{longtable}

\usepackage{booktabs}
\usepackage[load-configurations=version-1]{siunitx} 
\usepackage[T1]{fontenc}
\usepackage{lmodern}

\usepackage{amsmath}
\usepackage{multirow}
\usepackage{multicol}
\usepackage{todonotes}
\usepackage{mathtools}
\usepackage{graphicx}
\usepackage{listings}
\usepackage{caption}
\usepackage{subcaption}

\theorembodyfont{\upshape}
\theoremheaderfont{\scshape}
\theorempostheader{:}
\theoremsep{\newline}

\title[ChEBI2Logic]{ChEBI2Logic: Natural Language to Logic Translation for Chemical Classification}

\clearauthor{\Name{Aditya Ganesh Khedekar} \Email{aditya0by0@gmail.com} \\ 
\Name{Simon Flügel} \Email{simon.fluegel@uni-osnabrueck.de}  \\  
\Name{Till Mossakowski} \Email{till.mossakowski@uni-osnabrueck.de}\\
 \addr{Institute of Computer Science, Osnabrück University, Friedrich-Janssen-Str. 1,
 49076 Osnabrück, Germany}
}

\begin{document}
\maketitle              
\begin{abstract}
Chemical ontologies such as the Chemical Entities of Biological Interest (ChEBI) provide structured taxonomies for organizing chemical knowledge, but manually extending these taxonomies to new molecules remains a scalability challenge. We propose \textbf{ChEBI2Logic}, a pipeline for automatically translating natural language definitions of chemical classes in ChEBI into formal logic for rule-based and explainable chemical classification. ChEBI2Logic uses multi-shot LLM prompts with multiple feedback loops to generate and automatically validate logical definitions. As logical formalisms, ChEBI2Logic uses first-order logic (FOL) with TPTP syntax or ASP with gringo syntax.

The result is a classification system that is by design modular (auxiliary predicates are automatically generated and shared across definitions) and platform-independent (the definitions come in a standardized syntax which can be parsed by various tools). 
Besides classification, the definitions can also be used to verify ontological relations directly and identify new relations.

We evaluate ChEBI2Logic on 367 ChEBI classes using different LLMs. Among these models, Claude Opus 5.5 with gringo syntax achieves the strongest performance. In comparison to C3PO, a suite of LLM-generated Python classifiers, ChEBI2Logic achieves a higher F1 score (+17.4\,pp macro F1 comparing the best individual runs, +5.4\,pp comparing the ensembles). 
Our analysis identifies challenges for logic-based chemical classification. Overall, these results demonstrate the feasibility of natural language to logic translation for chemical classification.

\end{abstract}

\section{Introduction}
\label{sec:intro}

Chemical databases such as ChEMBL~\citep{zdrazilChEMBLDatabase20232024} (2.9 million compounds) and PubChem~\citep{kimPubChem2025Update2025} (124 million compounds) have aggregated vast amounts of chemical data.
Organising this data is necessary for many applications~\citep{hastingsStructurebasedClassificationOntology2012}.
Ontologies such as the Chemical Entities of Biological Interest (ChEBI)~\citep{malik2026chebi} ontology can provide such an organisation. 
ChEBI supplies users with a taxonomy of chemical classes, including identifiers, labels, definitions and formal relations to other classes.
However, adding new compounds to this taxonomy remains a challenge. 
As of version 237, ChEBI includes 61,548 manually verified entries. 
Scaling this up by a factor of more than 1,000 (which would be needed to classify all compounds in PubChem or other databases), is not feasible with manual assignment.

In this work, we propose ChEBI2Logic, a method for automating the classification of molecules in ChEBI.
ChEBI2Logic uses Large Language Models (LLMs) to formalize the natural language (NL) definitions of ChEBI with first-order logic (FOL) or answer set programming (ASP). 
In a multi-shot setting, the LLM is guided to produce syntactically valid and chemically sound formulas. 
The logical rule generation is based of the Learn-Evaluate-Iterate-Adapt (LEIA) algorithm first proposed in~\cite{mungallChemicalClassificationProgram2025a} for the generation of Python programs, resulting in a suite of classifiers called C3PO. 
We adapt LEIA to logic and extend it with feedback loops for syntactical errors as well as re-usable predicates that can be used across different definitions.
In the evaluation, the pipeline is applied to 367 ChEBI classes (Section~\ref{sec:chebi-results}).

The remainder of this paper is structured as follows: Section~\ref{sec:related-work} discusses related work. In Section~\ref{sec:methodology}, the ChEBI2Logic pipeline is introduced. This is followed by the evaluation (Section~\ref{sec:chebi-results}) and conclusions (Section~\ref{sec:conclusion}).

\section{Related Work}
\label{sec:related-work}

The ChEBI classification task has been quite successfully approached with
Deep Learning models such as LSTMs~\citep{hastingsLearningChemistryExploring2021}, Transformers~\citep{glauerChebifierAutomatingSemantic2024} and Graph Neural Networks~\citep{khedekar2025integrating}. However, these models struggle with classes where only a limited number of samples is available and offer little to no explanations for their predictions.
As an alternative to Deep Learning, a logic-based approach, ChemLog, has been put forward~\cite{flugelChemLogMakingMSOL2025,flugelDefiningPeptidesChEBI2026b}. The authors demonstrate that a logical formalization of chemical classes (here, using monadic second-order logic) is possible and scalable for automatic classification of large chemical datasets. However, ChemLog relies on hand-crafted rules, limiting its scalability. 
With natural language formalization, our goal is to automate this step.
The closest pendant to this work is the ChEBI Chemical Classification Program Ontology (C3PO)~\citep{mungallChemicalClassificationProgram2025a}. C3PO is a suite of Python programs in which each program determines whether a given molecule belongs to a ChEBI class.
The programs have been generated from ChEBI natural language definitions by LLMs. 

In this case study, the C3PO approach is adapted to formal logic. This has four main advantages: (1) The logical classification is inherently modular. While C3PO consists of programs that all act independently, with logical definitions, the molecule processing is separated from the classification and it is possible to share predicates between definitions. (2) A logical formalization can be used to verify the ontology's existing automatization. For instance, given a disjointness relation between two classes and FOL definitions of both, one can verify if the disjointness relation follows from the logical definition. (3) C3PO depends on Python and Python-specific cheminformatics libraries (e.g. RDKit,~\cite{landrum2013rdkit}). This can be seen as an advantage since Python is a wide-spread language to which state-of-the-art LLMs are well adapted. However, a platform-independent solution ensures long-term support and makes further improvements easier. The generated formulas can be used both with other preprocessing pipelines as well as different reasoning tools. 
(4) Logical definitions offer better intelligibility than a Python program. Of course, intelligibility depends on the reader, but generally speaking, the logical definitions are more concise and don't require understanding the individual RDKit functions.

\section{Methodology}
\label{sec:methodology}

This section explains how natural language formalization is applied to ChEBI. 
For a given class to be formalized, relevant attributes (name, definition and superclasses) are used as input to the ChEBI2Logic pipeline (Section~\ref{sec:chebi2fol}).
Based on this information, the LLM generates a logical definition.
This definition is validated against positive and negative samples. The samples are molecules that have been extracted from ChEBI and formalized to FOL structures (Section~\ref{sec:chebi-model-checking}). 



 \subsection{Molecule formalization}
 \label{sec:chebi-model-checking}
In order to classify molecules according to the constructed rules, we need a formalization of molecules in FOL.
For this purpose, the molecule formalization developed in~\cite{flugelChemLogMakingMSOL2025} is adopted. \cite{flugelChemLogMakingMSOL2025} represent each molecule as a first order structure. The non-hydrogen atoms of the molecule form the structure's domain while atom and bond properties are given as predicate extensions. Atom properties include atom type, charge, number of attached hydrogen atoms and chirality. Bonds get sorted by bond types (e.g. single or double bonds). As a global property of the molecule, the net charge is given.

For example, \textit{ethanol} would be formalized as:
\begin{small}
\begin{equation*}
\begin{split}
D & (\mathfrak{M}) = \{c_1, c_2, o_1\} \\
\mathfrak{M} & (\text{atom}) = \{c_1, c_2, o_1\} \\
\mathfrak{M} & (\text{c}) = \{c_1, c_2\},\quad 
\mathfrak{M}(\text{o}) = \{o_1\} \\
\mathfrak{M} & (\text{charge0}) = \{c_1, c_2, o_1\} \\
\mathfrak{M} & (\text{has3Hs}) = \{c_1\},\quad
\mathfrak{M}(\text{Has2Hs}) = \{c_2\},\quad
\mathfrak{M}(\text{Has1H}) = \{o_1\} \\
\mathfrak{M} & (\text{singleBond}) = \{(c_1, c_2), (c_2, c_1), (c_2, o_1), (o_1, c_2)\} \\
\mathfrak{M} & (\text{bond}) = \{(c_1, c_2), (c_2, c_1), (c_2, o_1), (o_1, c_2)\} \\
\mathfrak{M} & (\text{NetChargePositive}) = False \\
\mathfrak{M} & (\text{NetChargeNeutral}) = True,\quad
\mathfrak{M}(\text{NetChargeNegative}) = False \\
\end{split}
\end{equation*}
\end{small}
FOL definitions are given as equivalence relations to a 0-ary predicate.
With a model checker, one can verify whether the definition holds with regard to a FOL structure (i.e., a molecule).
In this work, we use the model checker implemented in ChemLog~\citep{flugelChemLogMakingMSOL2025}.
Alternatively, the FOL structure can be translated to background facts in an ASP program. Then, definitions are rules where the head predicate corresponds to a ChEBI class (cf. Section~\ref{subsec:fol_gen_with_asp}).

\subsection{ChEBI2Logic Pipeline}
\label{sec:chebi2fol}
\label{subsec:generation-pipeline}


\begin{figure}
    \centering
    \includegraphics[width=\linewidth]{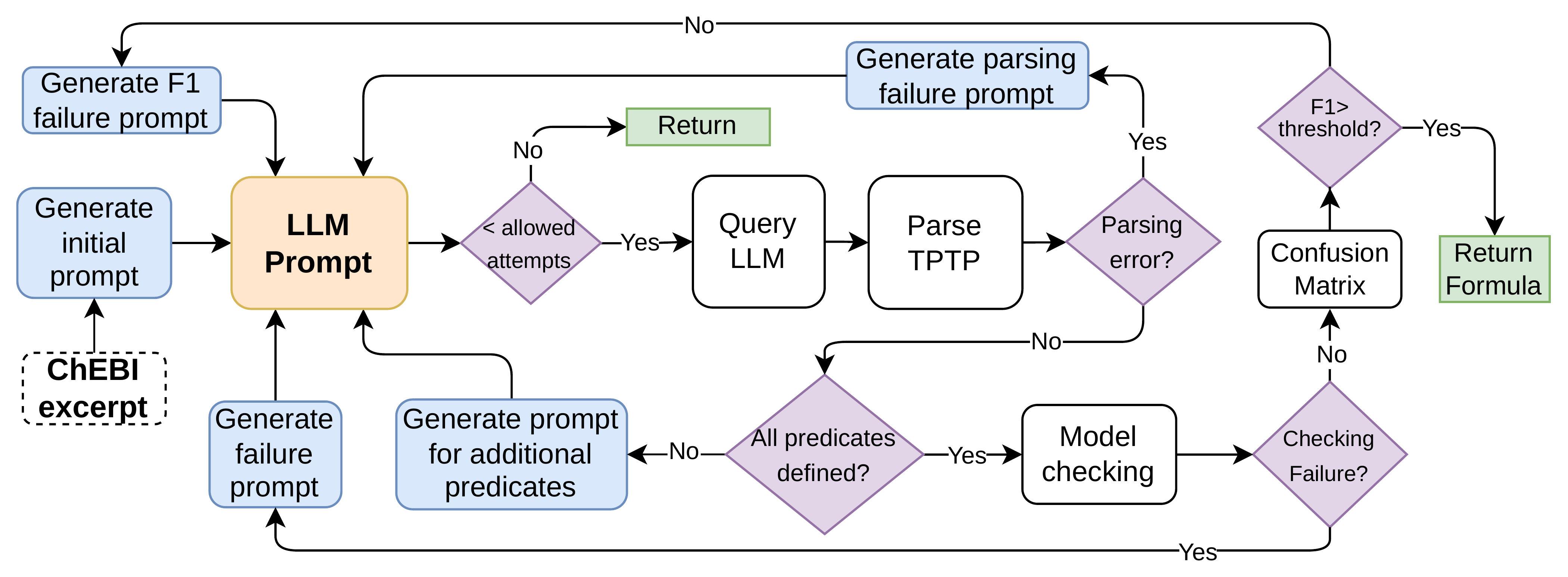}
    \caption{Overview of ChEBI2Logic Natural language to FOL generation pipeline.}
    \label{fig:chebi2fol}
\end{figure}

The central mechanism of the ChEBI2Logic pipeline (cf.\ Figure~\ref{fig:chebi2fol}) is an iterative refinement strategy that gets applied per target class. All prompts associated with a given class share the same context window, enabling the model to retain information from previous attempts, including earlier definitions, parsing errors, model-checking results, and misclassified samples. The pipeline terminates either when a valid definition achieves an F1 score exceeding the predefined acceptance threshold or when all attempts have been exhausted. 

To generate a formal definition for a given chemical class, we first extract the textual definition of the class and its outgoing relations (direct superclasses)  from ChEBI and prompt the LLM using the Chain-of-Thought (CoT) prompting technique \citep{wei2022chain}. The prompt instructs the model to perform several intermediate subtasks before generating the FOL formula. The first subtask is to identify the relevant portion of the ChEBI definition necessary for constructing the FOL representation. For example, the ChEBI class carboxylic acid (CHEBI:33575) has the following definition and superclasses:

\begin{quote}
``A carbon oxoacid carrying at least one ‒C(=O)OH group and having the structure RC(=O)OH, where R is any monovalent functional group. Carboxylic acids are the most common type of organic acid.

Outgoing Relation(s):
carboxylic acid is a carbon oxoacid, carbonyl compound, and organic acid.''
\end{quote}

In this case, only the first sentence of the definition and the outgoing relations are relevant for constructing the formal definition. The second subtask is to identify the relevant superclass mentioned in the definition for defining the logical formula. The third subtask asks the model to explain how the target class is defined in terms of the identified superclass and structural groups. For the final subtask, the model is instructed to generate the corresponding formal definition for the chemical class in TPTP syntax~\citep{sutcliffe2009tptp} or ASP with gringo syntax.

In addition, the system prompt contains the list of predicates used in the FOL structure (e.g., \texttt{charge1} for an atom with charge +1, or \texttt{bSINGLE} for a single bond), along with predicates corresponding to classes learned in previous iterations of the pipeline and any additional predicates introduced during the process. The system prompt is followed by a few-shot prompt consisting of two or three chemical classes from ChEBI, their definitions, and the expected outputs. All prompt templates are provided in Appendix~\ref{appendix:prompt_template}. 

However, including all learned predicates directly in the prompt, especially when scaling this methodology to thousands of classes in future work, would substantially increase the context length and token cost, especially when using proprietary models. Beyond cost, this also raises a performance concern -- \cite{liu2024lost} show that irrelevant information in the context window can reduce model performance, while \cite{shi2023large} show that the placement of relevant information within the context also matters. Therefore, for a given chemical class, the system prompt should include only the subset of known predicates that are likely to be useful for its FOL formalization. To achieve this, we provide an alternative in our pipeline to adopt a simplified version of retrieval-augmented approach inspired by \cite{lewis2020retrieval} where known predicates are stored as documents in a vector database, and the most relevant predicates are retrieved based on the target class definition together with the definitions of its ancestor classes. 

The produced definitions get parsed by a TPTP parser \citep{flugelChemLogMakingMSOL2025} 
or an ASP parser.
If parsing fails, the LLM is re-prompted with the corresponding error message and any additional debugging information. The model is then asked to analyze the mistake and regenerate a corrected formal definition. This process is repeated until either a valid formula is obtained or the maximum number of retry attempts are exhausted. 

After obtaining a valid formula, we check whether it contains predicates that are not yet defined. Such predicates are divided into two categories: (1) predicates corresponding to chemical classes present in our selected subset, and (2) all other unknown predicates. For predicates belonging to the first category, the generation pipeline is recursively invoked 
to ensure that these predicates are learned before they are used in downstream definitions. Since classes are processed in hierarchical order and already learned classes are marked to avoid relearning, this scenario is expected to occur rarely. 
Once all recursively invoked class predicates are successfully learned, they are removed from the unknown predicate list. Any class predicates that could not be learned successfully are transferred to the second category of unknown predicates.

For predicates in the second category, if any correspond to ChEBI classes (outside the dataset), we additionally retrieve their textual definitions from ChEBI. The LLM is then prompted with the set of unknown predicates together with any available chemical definitions and asked to generate definitions for these predicates. The generated output may also contain a revised definition of the original target class, in such cases, the updated definition replaces the previous one. 

The newly generated additional definitions for unknown predicates are again parsed and validated as described previously. Since the LLM is continuously informed of the complete set of currently known predicates through the dynamically updated system prompt, any new predicates introduced in these auxiliary definitions are expected to be defined within the same response. If they are not defined in the same response, an error is raised and the LLM is prompted again to provide a complete, closed set of definitions such that the dependency chain of predicates is resolved in a single pass.
If the model still fails to provide a closed definition set, the prompting process is repeated until either all dependencies are resolved or the maximum number of attempts is exhausted. Additional consistency and validity checks for both known and unknown predicates used in these provided auxiliary definitions are performed and described in Appendix \ref{appendix:subsec:additional_checks}.

Once the target chemical class and all supporting predicates have been successfully defined, the positive and negative training samples for that class are retrieved. The negative samples are all samples in the training dataset that do not belong to the positive samples of target class. The molecules get formalized (Section \ref{sec:chebi-model-checking}) and evaluated against the formal definition. 

If the generated definition achieves an F1 score above the acceptance threshold (in this work, 0.8 is used, following \cite{mungallChemicalClassificationProgram2025a}), the formal definition is accepted and the pipeline terminates. Otherwise, a set of 5 to 10 misclassified sample names (selection criteria are described in Appendix \ref{appendix:subsec:misclassified_samples}) together with their ChEBI textual definitions, when available, is provided to the LLM as feedback. This enables the model to refine its understanding of the class and generate an improved definition in the next attempt. All generated definitions and their corresponding scores are retained after each attempt. If no generated formula exceeds the acceptance threshold after all attempts are exhausted, the formula with the highest training F1 score is selected as the final definition. 

A class gets marked as \textit{failed to learn} if the pipeline is unable to generate a valid definition within the maximum number of allowed attempts, or if the highest training F1 score achieved across all attempts is zero. Such cases indicate that the model either failed to construct a syntactically valid representation of the class or produced definitions that are entirely ineffective against the provided samples.

\subsubsection{Definitions in FOL (TPTP syntax)}\label{fol_gen_with_tptp}
In this work, two formalisms for ChEBI2Logic are evaluated, first-order logic (FOL) with TPTP syntax and answer set programming (ASP). For both formalisms, pre-existing tools are used. 
The generation and evaluation stages for FOL formulas expressed in TPTP syntax incorporate several adaptations. As stated earlier, we utilize the Python-implemented Gavel parser~\footnote{\url{https://github.com/gavel-tool/python-gavel}} (previously used in \cite{flugel2025fowl}). 
The definitions are evaluated against molecules using the ChemLog model checker~\cite{flugelChemLogMakingMSOL2025}.
Reasoning in first-order logic is more computationally expensive than Horn programs \cite{cropper2022inductive}.  Preliminary experiments have shown that evaluating formulas containing numerous disjunctions or otherwise poorly constructed logical expressions can be excessively time consuming, frequently resulting in timeout errors. A detailed discussion on such timeout prone definitions is provided in Appendix~\ref{appendix:timeout_fols}. In particular, evaluating all negative samples, which constitute almost the entire training dataset for each target class, can result in a significant computational overhead.  

To address this limitation, negative samples are selected based on their label distance from the target class, under the assumption that samples closer to the target label provide more informative feedback to the LLM. Further details of the negative sample selection strategy are provided in Appendix \ref{appendix:subsec:negative_samples}. During training, model checking for each generated FOL definition is subject to a time limit of 10 minutes. The corresponding F1 score is then calculated based on the samples evaluated within this time limit.

Furthermore, the TPTP implementation reflects an earlier development stage of the pipeline. Consequently, outgoing relations were not included in the chemical definitions provided to the LLM as prompts. In addition, rather than restricting the system prompt to predicates relevant to the target definition, all predicates learned in previous iterations were included.

\subsubsection{Definitions in ASP}\label{subsec:fol_gen_with_asp}
As the second formalism, ASP is used. It is based on stable model semantics, which, unlike FOL, includes a closed-world assumption and is non-monotonic.
ASP allows for a comparatively more computationally efficient evaluation ~\cite{cropper2022inductive}. Therefore, unlike the TPTP implementation, we evaluate all negative samples for the target class.

Another difference concerns the prompting strategy. Instead of using Chain-of-Thought (CoT) prompting with explicitly defined intermediate reasoning steps, we employ the adaptive thinking mode of the LLM. This eliminates the need to explicitly specify intermediate reasoning steps in the prompt, allowing the model to generate the ASP program directly from the chemical definition. 

\subsubsection{Sorting by Hierarchy}
The pipeline described in this section is applied to each target class of the dataset. However, since the pipeline can reuse existing definitions, the order of target classes is relevant. 
Here, classes with the largest number of members are processed first, while those with fewer members are processed later. This ordering ensures that the pipeline begins with more abstract classes located higher in the ChEBI hierarchy, allowing their learned predicates to be reused in definitions of descendant or other related classes. For example, \textit{primary alcohol} (CHEBI:15734) is a subclass of \textit{alcohol} (CHEBI:30879). Therefore, it makes sense to first learn a predicate for alcohol before formalizing primary alcohol. This enables reuse the \texttt{alcohol} predicate when defining primary alcohol. 
This ordering ensures that a subclass is never defined before its superclass (given that both are part of the dataset).

\section{Results}
\label{sec:chebi-results}

\subsection{Learned Definitions}
\label{subsec:learned_defs}

We evaluate our approach using different LLMs depending on the target formalisation. For TPTP based formula generation, we employ three models: Claude Opus 4.6 by Anthropic and two open-weight models, GPT-OSS 120B and Mistral Small 24B. For ASP based formula generation, we use Claude Opus 5.5 and Claude Haiku 5.5. For each model, we executed the generation pipeline described in Subsection \ref{subsec:generation-pipeline} to learn a definition for each 367 chemical classes present in C3PO dataset. The number of attempts is limited to four per target class, corresponding to the four feedback loops implemented in our pipeline, ensuring that all available refinement opportunities are utilized in the worst-case scenario. Furthermore, this parameter is consistent with the number of attempts used in \cite{mungallChemicalClassificationProgram2025a}.

If the pipeline fails to generate a valid definition or if the generated definition achieves an F1 score of 0 for a given class, the class is marked as \textit{failed to learn}. To evaluate model performance beyond complete generation failures, chemical classes marked as \textit{failed to learn} are excluded when computing the performance metrics for each model. 

For TPTP based formula generation, Claude Opus 4.6 successfully generates FOL definitions for 231 out of the 367 chemical classes. The other two models, GPT-OSS 120B and Mistral Small 24B, fail to generate valid FOL definitions more often, producing 171 / 139 definitions. Among the three models evaluated, Claude Opus 4.6 achieves the highest number of successfully generated definitions. The distribution of F1 scores across chemical classes, together with the number of classes marked as \textit{failed to learn} for each model, is reported in Table \ref{tab:train_distribution} in Appendix \ref{appendix:add_details}. A detailed analysis of the failures and their underlying causes for the remaining 136 classes is provided in Appendix \ref{appendix:failure_analysis}.
In contrast, for ASP based formula generation, both Claude Opus 5.5 and Claude Haiku 5.5 successfully generate ASP programs for all 367 chemical classes.

The resulting performance metrics on the training set during the generation stage for both formalization approaches are reported in Table \ref{tab:train_model_performance}. Since these metrics are computed using only successfully generated definitions, the TPTP results are subject to substantial selection bias compared with the ASP results. Specifically, the metrics for Claude Opus 4.6 are based on only 231 chemical classes, whereas the ASP based models are evaluated on all 367 classes. Consequently, the higher performance observed with ASP based formalization should be interpreted with caution. This difference may be attributable not only to the underlying formalization approach but also to the different models employed and the other methodological differences described in Sections~\ref{fol_gen_with_tptp} and~\ref{subsec:fol_gen_with_asp}.

Among the TPTP based approaches, Claude Opus 4.6 consistently achieves the strongest performance in generating FOL definitions, both in terms of the distribution of F1 scores and aggregate evaluation metrics. This finding is expected, given that Claude Opus 4.6 is a proprietary model that is generally considered to have substantially greater capabilities than the open weight alternatives evaluated in this study.

For the subsequent comparison with C3PO on the validation set (Section~\ref{subsec:comparision_with_c3po}), we therefore select the ASP based formalization approach. Both models employed for ASP formalization successfully generate definitions for all chemical classes, avoiding the selection bias introduced by excluding classes for which definition generation fails. Furthermore, ASP based formalization achieves the highest F1 scores in the generation stage, making it the more suitable approach for the subsequent comparison.

\begin{table}[tb]

\centering
\caption{Generation performance comparison of different models and formalizations on the training set. Models used: Claude Opus 4.6 / 5.5, Claude Haiku 5.5, GPT-OSS 120B (GPT), Mistral Small 24B (Mistral).}
\label{tab:train_model_performance}
\begin{tabular}{llcccccc}
\toprule
& & \multicolumn{3}{c}{Micro} & \multicolumn{3}{c}{Macro} \\
\cmidrule(lr){3-5} \cmidrule(lr){6-8}
Formalization & Model & Prec. & Recall & F1 & Prec. & Recall & F1 \\
\midrule
TPTP 
& Opus 4.6 
& 0.678
& 0.919 
& \textbf{0.780} 
& 0.673 
& 0.861 
& \textbf{0.696} \\
TPTP &
GPT
& 0.541
& 0.705 
& 0.612 
& 0.495 
& 0.680 
& 0.462 \\
TPTP & 
Mistral 
& 0.416
& 0.764 
& 0.539 
& 0.378 
& 0.743 
& 0.393 \\
\midrule
ASP & 
Opus 5.5
& 0.855 
& 0.890
& \textbf{0.867}
& 0.797
& 0.884
& \textbf{0.806} \\
ASP 
& Haiku 5.5
& 0.811 
& 0.853
& 0.831 
& 0.764
& 0.847
& 0.760 \\

\bottomrule
\end{tabular}
\end{table}

\subsection{OWL Axiom Inference}
We have evaluated the learned definitions of the strongest FOL model (Claude Opus 4.6) against OWL axioms from the ChEBI ontology. In particular, we take subsumption and disjointness relations between classes for which the LLM has produced formulas (i.e., excluding \textit{failed to learn} classes).
This results in a set of 237 OWL axioms which have been translated to FOL. With the theorem prover Vampire~\citep{kovacs2013first}, we have verified for each relation whether it is entailed by the learned FOL formulas.
In total, 171 relation are entailed and 56 are not entailed. The remaining 10 relations resulted in timeouts.

In addition, the LLM-generated FOL definitions can also be used to suggest new ontological relations. 
For instance, the FOL definitions entail that \textit{isothiocyanate} (CHEBI:2468) is a subclass of \textit{organonitrogen compound} (CHEBI:26195). As of this writing, this relation is not yet included in ChEBI.


\subsection{Comparison with C3PO}
\label{subsec:comparision_with_c3po}
\label{subsec:validation_pipeline}
\label{subsec:c3po_results_and_discussion}

To ensure a fair and consistent comparison with C3PO (\cite{mungallChemicalClassificationProgram2025a}), we validate our learned definitions on the same holdout samples used by C3PO. Specifically, we retrieve all positive samples marked for validation in the their dataset for all the classes. We treat all remaining validation samples that are not positive instances of the target class as negative samples, following the same protocol as them. As C3PO provides generated Python programs for 343 ChEBI classes, the comparison is performed on the 343 classes common to both sets. 

C3PO generates Python programs using multiple LLMs and constructs an ensemble by selecting the best performing program for each chemical class across all nine models. We refer to this approach as \textit{Ensemble C3PO}. Additionally, we compare our approach to the best performing individual model reported in their study, o3-mini.

Similarly, we construct an ensemble from the two LLMs used for ASP based formula generation, selecting the best performing definition for each chemical class. We refer to this approach as \textit{Ensemble ChEBI2Logic}. Finally, we combine the predictions of \textit{Ensemble C3PO} and \textit{Ensemble ChEBI2Logic} by selecting the best performing definition for each class across both ensembles. We refer to this combined approach as \textit{Logic + C3PO}.





\begin{table}[h]
\centering
\caption{Comparison between ChEBI2Logic and C3PO based on he validation set (using the 343 classes for which C3PO programs exist). The evaluation is split into single models (our best models, ASP with Haiku / Opus against C3PO best model, o3-mini) and ensembles selected by class-wise train-F1 (C3PO's ensemble, our Haiku / Opus ASP runs, C3PO + our ASP runs).}
\label{tab:validation_peformance}
\begin{tabular}{lcccccc}
\toprule
 & \multicolumn{3}{c}{Micro} & \multicolumn{3}{c}{Macro} \\
 \cmidrule(lr){2-4} \cmidrule(lr){5-7}
Method & Prec. & Recall & F1 & Prec. & Recall & F1 \\
\midrule
C3PO (o3-mini)
& 0.174
& 0.768
& 0.135
& 0.264
& 0.776
& 0.309 \\
ASP (Haiku 5.5)
& 0.127
& 0.854
& 0.222
& 0.366
& 0.832
& 0.442 \\
ASP (Opus 5.5)
& \textbf{0.192}
& \textbf{0.888}
& \textbf{0.316}
& \textbf{0.394}
& \textbf{0.873}
& \textbf{0.483} \\
\midrule
Ensemble C3PO
& 0.167
& 0.763
& 0.274
& 0.397
& 0.756
& 0.452 \\
Ensemble ChEBI2Logic
& 0.216
& \textbf{0.860}
& 0.345
& 0.423
& \textbf{0.851}
& 0.506 \\
Logic + C3PO
& \textbf{0.221}
& 0.803
& \textbf{0.346}
& \textbf{0.465}
& 0.801
& \textbf{0.534} \\
\bottomrule
\end{tabular}
\end{table}

The resulting performance metrics are reported in Table~\ref{tab:validation_peformance}. ChEBI2Logic consistently outperforms C3PO under both comparison settings: when comparing the best performing individual models (o3-mini and ASP with Claude Opus 5.5) and when comparing the respective ensembles (Ensemble C3PO and Ensemble ChEBI2Logic). Notably, our best performing individual model, ASP (Claude Opus 5.5), surpasses Ensemble C3PO in both micro and macro-F1 scores. 
Even when using a less capable model, Claude Haiku 5.5, ChEBI2Logic achieves a higher performance than C3PO (o3-mini) and is only slightly behind the Ensemble C3PO.

In all settings, combining the best definitions of different LLMs / formalizations (based on the training F1 score) improves validation performance. The overall highest macro F1 score is achieved when using both ASP programs from ChEBI2Logic as well as C3PO Python programs. 
This indicates that, for a practical setting, a combination of different strategies might be the best way forward.

\subsubsection{Per-class comparison}
\begin{figure}
    \centering
    \includegraphics[width=\linewidth]{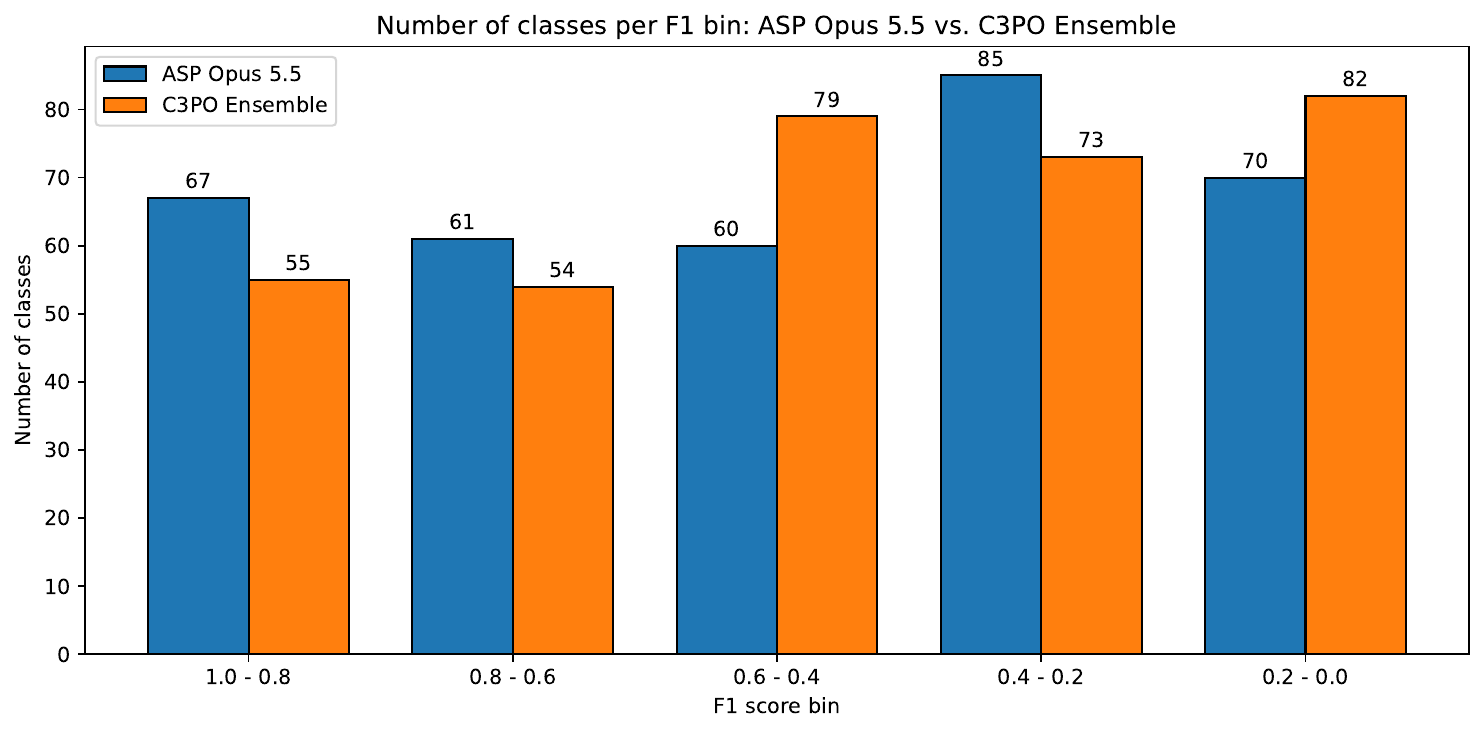}
    \caption{Class-wise Comparison with Ensemble C3PO}

    \label{fig:classwise_histo}
\end{figure}

Figure~\ref{fig:classwise_histo} provides a comparison of the per-class F1-score distributions achieved by ASP (Claude Opus 5.5) and Ensemble C3PO. ASP achieves higher numbers of chemical classes in both the 0.8--1.0 and 0.6--0.8 F1-score ranges, with 67 and 61 classes, respectively, compared to 55 and 54 for Ensemble C3PO. In particular, 128 classes achieve an F1 score of at least 0.6 with ASP Opus 5.5, compared to 109 with Ensemble C3PO. Furthermore, ASP Opus 5.5 achieves the highest number of classes in the 0.4--0.2 interval (85 compared to 73). Conversely, Ensemble C3PO has more classes in the two lowest-performing intervals, particularly in the 0.2--0.0 range (82 compared to 70). Overall, the distribution indicates that ASP shifts more chemical classes towards higher F1 scores, demonstrating stronger per-class classification performance than Ensemble C3PO.




\subsubsection{Example: 1-acyl-sn-glycero-3-phosphoserine}

To further analyze these results, we present a detailed comparison on a representative class where our approach (ASP Opus 5.5) significantly outperforms the corresponding Ensemble C3PO python program, and a class where our definition performs substantially worse.

We consider the chemical class \textit{1-acyl-sn-glycero-3-phosphoserine} (CHEBI:52603), where the ASP definition achieves a perfect validation F1 score whereas the corresponding program for the class achieves only a validation F1 score of 0.161. The chemical class is defined in ChEBI as:

\begin{quote}
An sn-glycerophosphoserine compound having an acyl substituent at the 1-hydroxy position.
\end{quote}

For comparison, we examine the corresponding Python program generated by C3PO from the official repository\footnote{Full program: \url{https://github.com/chemkg/c3p/blob/main/c3p/programs/1_acyl_sn_glycero_3_phosphoserine.py}}.
The Python program uses 3 SMARTS expressions. If a molecule matches all 3, the program returns True:
\begin{lstlisting}[language=Python, breaklines=true, basicstyle=\ttfamily\small]
glycerol_pattern = Chem.MolFromSmarts("O[C@@H](CO[P](=O)(O)OC[C@H](N)C(=O)O)CO")
phosphoserine_pattern = Chem.MolFromSmarts("P(=O)(O)OC[C@H](N)C(=O)O")
acyl_pattern = Chem.MolFromSmarts("C(=O)OC[C@H](O)")  
\end{lstlisting}

For the same class, ChEBI2Logic has generated the following ASP definition:

\begin{flushleft}
\ttfamily\small
\setlength{\parindent}{0pt}
\setlength{\hangindent}{2em}

\textbf{chebi\_52603(M)} :- has\_atom(M, C1), acyloxyMethylene(C1), bSINGLE(C1, C2), c(C2), has\_1\_hs(C2), bSINGLE(C2, OH), o(OH), has\_1\_hs(OH), bSINGLE(C2, C3), C3 != C1, c(C3), has\_2\_hs(C3), bSINGLE(C3, O3), o(O3), bSINGLE(O3, P), p(P), serylOxyOnPhosphorus(P), not cip\_code\_S(C2).

\medskip
\hangindent=2em
\textbf{acyloxyMethylene(C1)} :- c(C1), has\_2\_hs(C1), bSINGLE(C1, O1), o(O1), bSINGLE(O1, CA), c(CA), bDOUBLE(CA, OA), o(OA), bSINGLE(CA, R), c(R).

\medskip
\hangindent=2em
\textbf{serylOxyOnPhosphorus(P)} :- bSINGLE(P, O4), o(O4), bSINGLE(O4, CB), c(CB), has\_2\_hs(CB), bSINGLE(CB, CAl), c(CAl), has\_1\_hs(CAl), bSINGLE(CAl, N), n(N), bSINGLE(CAl, CX), c(CX), bDOUBLE(CX, OX1), o(OX1), bSINGLE(CX, OX2), o(OX2), OX1 != OX2.
\end{flushleft}

\begin{figure}
    \centering
    \includegraphics[width=0.49\linewidth]{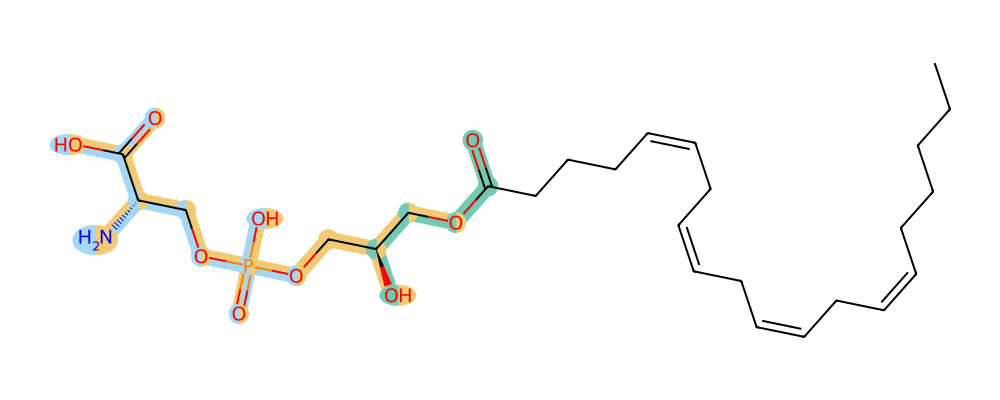}
    \hfill
        \includegraphics[width=0.49\linewidth]{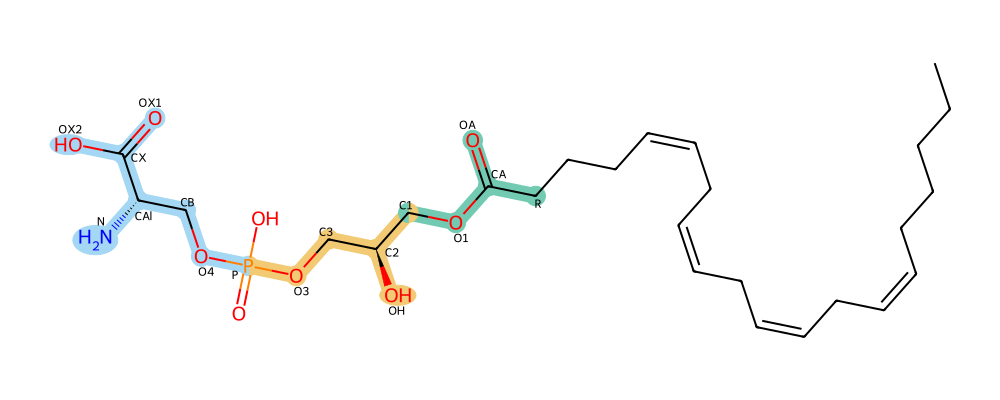}
    \caption{C3PO (left) and ASP (right) rules applied to \textit{1-arachidonoyl}-sn\textit{-glycero-3-phospho-\textsc{l}-serine} (CHEBI:85435). Portions of the molecule covered by a SMARTS expression / ASP rule are highlighted. Yellow: glycerol pattern / main rule, blue: phosphoserine pattern / serylOxyOnPhosphorus, green: acyl pattern / acyloxy methylene.}
    \label{fig:chebi-85435}
\end{figure}

Both definitions work by splitting the class definition into several structural patterns (cf. Figure~\ref{fig:chebi-85435}). The glycerol pattern of C3PO captures the glycerol backbone and the phosphoserine group at position 3 (the latter is also expressed by the redundant phosphoserine pattern), the acyl pattern captures the ester linkage at position 1. The ASP rule expresses the glycerol backbone and the phosphorous atom in its main rule, attaching the serine and acyl groups at either end.

\begin{figure}
    \centering
    \includegraphics[width=0.49\linewidth]{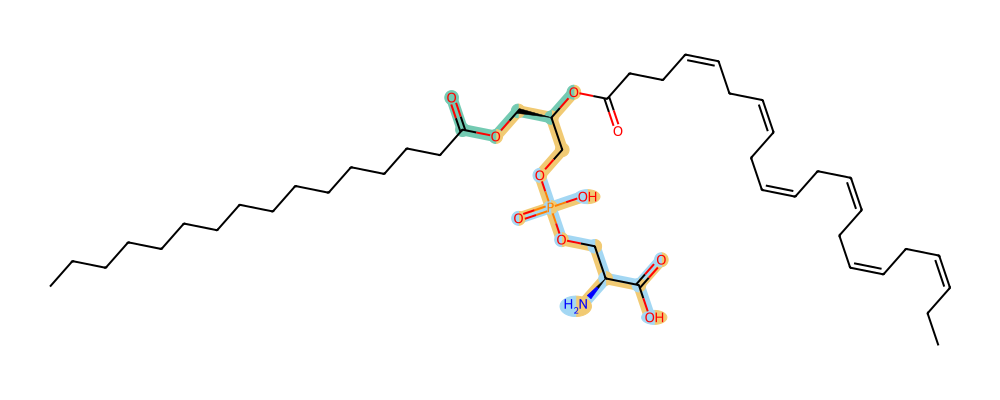}
    \hfill
        \includegraphics[width=0.49\linewidth]{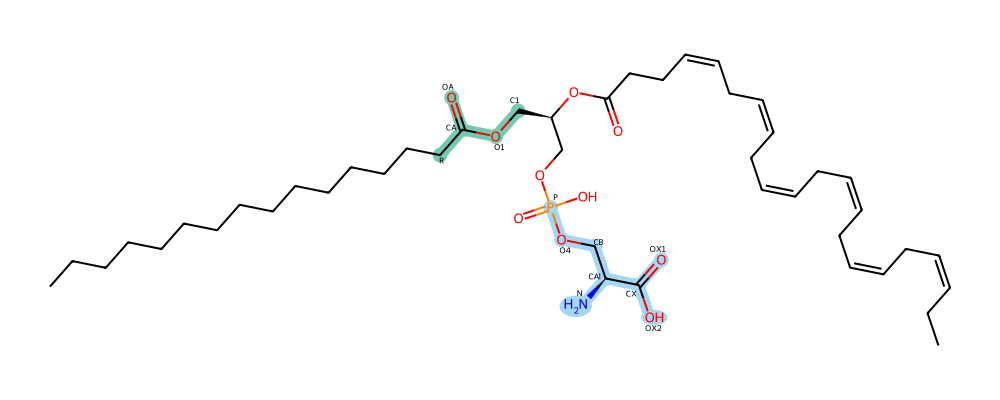}
    \caption{C3P (left) and ASP (right) rules applied to \textit{2-arachidonoyl}-sn-\textit{glycero-3-phospho-\textsc{l}-serine} (CHEBI:78703)m a phosphatidylserine with acyl groups at positions 1 and 2. Portions of the molecule covered by a SMARTS expression / ASP rule are highlighted. Yellow: glycerol pattern, blue: phosphoserine pattern / serylOxyOnPhosphorus, green: acyl pattern / acyloxy methylene. The C3PO program incorrectly returns \textit{True} for this molecule, while the ASP main rule does not fire.}
    \label{fig:chebi-78703}
\end{figure}

On the validation set, the C3PO program yields 73 false positives and 0 false negatives, whereas the ASP definition produces no false positives or false negatives on the same set. 
The main reason for this difference is the handling of the OH group at the glycerol C2 carbon. The ASP rule explicitly restricts it to OH (\verb|has_1_hs(OH)|) while the C3PO program doesn't. This means that the SMARTS patterns also fire if another group is attached at that position (cf. Figure~\ref{fig:chebi-78703}).
There are other potential problems with the C3PO program which do not occur in the validation set: The SMARTS patterns specify stereochemistry, but it is never applied (RDKit only uses stereochemistry if the \verb|useChirality| flag is set). Also, the SMARTS patterns are applied independently. This means that the program accepts any molecule which matches the SMARTS patterns, even when the patterns are matched by different parts of the molecule.

This highlights a fundamental difference between C3PO and the logical formalization: The logical formalization separates the parsing of molecular features from the rules applied to each class. Setting or not setting flags like RDKit's stereochemistry flag is not a per-class decision but a global decision made when formalizing molecules. This has the advantage that it eliminates a source of potential errors and inconsistencies in the handling of molecules (like in the example above). But it also means that knowledge of all potentially relevant molecular features is required in advance. This can be a drawback when a class is defined by complex of unforeseen chemical properties.

\subsubsection{Example: wax ester}
We now turn to \textit{wax ester} (ChEBI:10036), where ChEBI2Logic performs substantially worse than the C3PO program\footnote{\url{https://github.com/chemkg/c3p/blob/main/c3p/programs/wax_ester.py}}. \textit{Wax ester} is defined as follows: 
\begin{quote}
A fatty acid ester resulting from the condensation of the carboxy group of a fatty acid with the alcoholic hydroxy group of a fatty alcohol.
\end{quote}

The C3PO program starts by searching for exactly one \verb|C(=O)O| ester SMARTS pattern. Based on that pattern, it traverses the fatty acid and fatty alcohol, requiring each to have at least 12 carbon atoms. It then checks for the absence of a list of functional groups as well as ring structures (returning False if any of the functional groups or rings are found). On the validation set, C3PO achieves an F1 score of 0.976 (0 FPs, 1 FN).

ChEBI2Logic achieves an F1 score of only 0.239 (FN = 0, FP = 134) for the same class using the following program:

\begin{flushleft}
\ttfamily\small
\setlength{\parindent}{0pt}

\hangindent=2em
\textbf{chebi\_10036(M)} :- waxEsterLinkage(M), not waxEsterHasNonCOAtom(M), not waxEsterHasAromaticBond(M), \#count\{ C : has\_atom(M, C), c(C) \} >= 10, \#count\{ O : has\_atom(M, O), o(O) \} = 2.

\medskip
\hangindent=2em
\textbf{waxEsterLinkage(M)} :- has\_atom(M, C1), c(C1), bDOUBLE(C1, O1), o(O1), bSINGLE(C1, O2), o(O2), O1 != O2, bSINGLE(O2, C3), c(C3), C3 != C1, not carbonylCarbon(C3), bSINGLE(C1, C2), c(C2), has\_bond\_to(C2, C4), c(C4), C4 != C1, has\_bond\_to(C3, C5), c(C5).

\medskip
\hangindent=2em
\textbf{waxEsterHasNonCOAtom(M)} :- has\_atom(M, A), not c(A), not o(A).

\medskip
\hangindent=2em
\textbf{waxEsterHasAromaticBond(M)} :- has\_atom(M, A), bAROMATIC(A, \_).
\end{flushleft}

Examining its conversation  history (provided in the Supplementary Material~\ref{sec:suppl_material}) reveals that a valid formula was produced in the second attempt with a training F1 score of 0.26. The remaining attempts were exhausted in refining the definitions based on the provided feedback, which did not lead to any improvement in the F1 score. 
The final definition consists of 5 checks: The central ester linkage, the absence of atom types other than carbon and oxygen, the absence of aromatic bonds, and global counts of at least 10 carbon and exactly 2 oxygen atoms.

The false positives for the ASP rule fall into two groups: ring structures and short side chains. For instance, \textit{6-decanolide} (CHEBI:180234) fulfills all the conditions set by the ASP program, but the ester group is inside the ring, meaning that there are no separate acid and alcohol chains. 
\textit{Ethyl 3-octenoate} (CHEBI:180221) is an ethyl ester (2 carbon atoms in the alcohol part) which does not fulfill the ChEBI definition of a fatty alcohol (``a chain of 3 to greater than 27 carbon atoms''). Since the ASP program only checks the global number of carbon atoms, this problem is not recognized.

The latter issue could have been prevented by a separate traversal of the carbon chains, similar to the C3PO Python program. While this is theoretically possible in ASP, the LLM has decided against this option. A reason could be that it did not recognize a recursive definition as a suitable option since there is no such example in the prompt. 

While the ASP definition is too lax, the C3PO program's restrictions might be too tight. The validation false negative, \textit{decyl palmitate} (CHEBI:84063) is one example for that: Its alcohol chain only contains 10 carbon atoms (instead of the required 12). Nevertheless, this is well above the minimum set out by ChEBI (at least 3 carbon atoms).

\section{Conclusion}
\label{sec:conclusion}
In this work, we have presented ChEBI2Logic, a pipeline for LLM-based Natural language (NL) to logic translation. 
ChEBI2Logic allows for an automated formalization of existing definitions in the chemical domain.
The resulting logical definitions can be used as an explainable classification tool for molecule data, while also enabling downstream reasoning tasks such as verifying logical relations between chemical classes and suggesting new relations. In the experiments, the pipeline has been applied to 367 classes from the ChEBI ontology.

Two formalisms for chemical definitions were proposed, FOL and ASP. For FOL formula generation (using TPTP syntax), three LLMs have been evaluated: Claude Opus 4.6 and two locally deployed open-weight models, GPT-OSS 120B and Mistral Small 24B. Among these models, Claude Opus 4.6 achieved the strongest performance, successfully generating FOL definitions for 231 out of 367 chemical classes. However, TPTP-based generation remains constrained by the computational cost of model checking, with poorly constructed or complex definitions frequently resulting in timeouts. Consequently, the generation process can only leverage partial feedback obtained from  limited number of evaluated samples, potentially restricting the model's ability to refine its definitions.

The generated TPTP definitions have been compared to existing OWL axioms from ChEBI. Of the 237 translated subsumption and disjointness relations considered, 171 were entailed by the generated FOL definitions. This finding suggests that the learned FOL definitions may serve as a useful resource for identifying potentially missing relations in ChEBI.

The second formalism, ASP, provided overall stronger results. It was able to successfully produce definitions for all 367 chemical classes (using Claude Haiku 5.5 and Opus 5.5). With the existing tooling, this approach is more computationally efficient compared to FOL, avoiding timeouts. Consequently, ChEBI2Logic was able to evaluate ASP definitions on the full training set, providing better feedback to the LLM. 

In an evaluation against C3PO, a classification system based on LLM-generate Python program, ChEBI2Logic outperforms C3PO on a set of 348 ChEBI classes, increasing the macro F1 score by 17.4\,pp (comparing the best individual models) / 5.4\,pp (comparing the ensembles). These results suggest that the logical definitions capture the underlying structural patterns of chemical classes more effectively than the corresponding Python programs. 
However, due to the recent progress of LLMs (this work uses a newer set of LLMs compared to C3PO), further evaluation is necessary to isolate the effect of the formalism (Python / FOL / ASP).
Besides classification performance, representing these patterns as logical definitions offers the additional advantages with regards to modularity and explainability.

Our analysis shows that a NL to FOL translation for chemical classification such as ChEBI is feasible and, for most of the classes, outperforms existing approaches. 
Nevertheless, some limitations remain. For instance, ChEBI2FOL is not yet making full use of the ChEBI hierarchy. In the evaluation on a subset of ChEBI, the LLM has often generated predicates corresponding to a superclass outside the evaluated subset. Hence, these predicates were treated as regular auxiliary predicates, not using the information available for the superclass. In future work, we plan to extend recursive learning beyond selected subset to learn them in same way as classes that are part of the dataset, so that they are learned in a robust way before being used as base predicates. Allocating more refinement attempts to such base classes which lie higher up in ontology could further improve the quality. More generally, LLM pretraining has been shown to improve the quality of FOL formulas~\citep{vossel2025advancing}.

Overall, ChEBI2Logic demonstrates that LLM generated logical definitions can  provide an intelligible and ontology aware alternative to python programs. Moreover, the logical definitions can be used to confirm existing ontology axioms and even derive new ontology axioms. The results indicate a promising direction for combining large language models, symbolic logic, and chemical ontologies for scalable and explainable chemical classification.

\section*{Declarations}

\subsection{Availability of Data and Materials}\label{sec:suppl_material}

Supplementary data is available at \url{https://zenodo.org/records/24698341}. Code repository used for this work:  chebai-NL2FOL (\url{https://github.com/ChEB-AI/chebai-NL2FOL})

\subsection{Competing Interests}
The authors have no relevant financial or non-financial interests to disclose.

\subsection{Funding}
This work has been funded by the Deutsche Forschungsgemeinschaft (DFG, German Research Foundation) -- 522907718 and 456666331.

\subsection{Author contributions}

Conceptualisation: AGK, SF; Methodology: AGK, SF; Formal analysis and investigation: AGK SF; Software: AGK, SF; Writing -- original draft preparation: AGK SF; Writing -- review and editing: AGK, SF, TM; Funding acquisition: TM; Supervision: SF, TM .

\subsection{Acknowledgements}
Not applicable.

\bibliography{bibliography}

\appendix

\section{First Appendix}\label{apd:first}

\subsection{Additional Consistency and Validity Checks}\label{appendix:subsec:additional_checks}

As described in Section \ref{subsec:generation-pipeline}, additional FOL definitions generated for unknown predicates appearing in the FOL formula of the target chemical class are subjected to further consistency and validity checks. These checks are divided into two categories: 

\begin{enumerate}
    \item Checks for unknown predicates appearing directly in the target class FOL definition, for which additional FOL definitions are generated.
    
    \item Checks for unknown predicates introduced within these additional FOL definitions.
\end{enumerate}

\paragraph{Checks for Unknown Predicates in the Target Class Definition}

For unknown predicates occurring directly in the target class definition, the following checks are performed:

\begin{itemize}
    \item[(A)] The LLM may generate definitions for predicates corresponding to C3PO classes that have already been successfully learned, even when these predicates are not part of the unknown predicate set which were prompted to model. In such cases, these redefinitions are discarded and the previously learned definitions are retained.

    \item[(B)] If a predicate corresponds to a C3PO class that was previously processed but marked as \textit{failed to learn}, the generated definition is accepted and used as a supporting definition for the target class.

    \item[(C)] If a predicate corresponds to a C3PO class that has not yet been learned, the ChEBI2Logic pipeline is recursively invoked to learn the corresponding definition before proceeding.
\end{itemize}

\paragraph{Checks for Unknown Predicates in Additional Definitions}

Additional FOL definitions generated for supporting predicates may themselves introduce new unknown predicates. For these predicates, the following validation steps are performed:

\begin{itemize}
    \item[(A)] If an unknown predicate corresponds to the target class predicate itself, a circular dependency error is raised. If the maximum number of attempts has not been exhausted, the error is provided to the LLM and re-prompting is performed.

    \item[(B)] If the predicate corresponds to an already learned C3PO chemical class predicate, the previously learned definition is reused and the newly generated definition is ignored.

    \item[(C)] If the predicate corresponds to a C3PO class that has not yet been learned, recursive learning is triggered to obtain its definition before continuing.

    \item[(D)] If the generated additional definitions introduce predicates that were neither included in the original unknown predicate set nor defined within the provided additional definitions, an error is raised. The LLM is then re-prompted to generate a complete set of definitions such that the dependency chain is closed in a single pass and all newly introduced predicates are explicitly defined.
\end{itemize}

These consistency checks ensure that generated FOL definitions remain logically coherent, avoid redundant or conflicting definitions, and maintain a closed dependency structure across recursively learned predicates.

\subsection{Misclassified samples selection}\label{appendix:subsec:misclassified_samples}

When a generated FOL definition fails to achieve the required F1-score threshold, selected misclassified samples are provided to the LLM as feedback for subsequent refinement in FOL formula in next attempt. Since presenting all misclassified examples would unnecessarily increase prompt length and context usage, we employ a targeted selection strategy to identify the most informative subset of errors.

The model checking process produces two categories of misclassified samples: false positives (FP), corresponding to negative samples incorrectly classified as belonging to the target class, and false negatives (FN), corresponding to positive samples that were not matched by the generated FOL definition. To determine which error category should be emphasized during feedback generation, we first compute the proportion of false positives and false negatives relative to the total number of negative and positive samples, respectively:

\begin{equation}
FP_{ratio} = \frac{|FP|}{|NegativeSamples|}
\end{equation}

\begin{equation}
FN_{ratio} = \frac{|FN|}{|PositiveSamples|}
\end{equation}

Based on these ratios, the following heuristic is applied:

\begin{itemize}
    \item \textbf{Case A}: If the false negative ratio is below 10\% while the false positive ratio exceeds 10\%, feedback prioritizes false positive examples, since over generalization of the FOL formula for the chemical class is considered the dominant failure mode.

    \item \textbf{Case B}: If the false positive ratio is below 10\% while the false negative ratio exceeds 10\%, feedback prioritizes false negative examples, indicating that the generated formula is overly restrictive.

    \item \textbf{Case C}: In all other scenarios, examples from both false positive and false negative categories are included.
\end{itemize}

For each selected category, up to a predefined maximum number of examples are chosen (which is 5 for our experiments). Misclassified chemicals that have textual definitions available in ChEBI are prioritized, since such definitions provide additional semantic context is more likely to help LLM providing a more accurate formula. If insufficient examples with definitions are available, remaining slots are filled using misclassified samples without definitions.

Each selected example is represented using the chemical name and, when available, its textual definition extracted from ChEBI. The resulting feedback message provided to the LLM includes:

\begin{enumerate}
    \item The current F1 score achieved by the generated FOL definition.
    \item The names of selected false positive examples and their definitions (applicable only in Case A or Case C).
    \item The names of selected false negative examples and their definitions (applicable only in Case B or Case C).
\end{enumerate}

\subsection{Negative Sample Selection Strategy for FOL Formalization}\label{appendix:subsec:negative_samples}
For performance reasons, we have limited the number of negative training examples used evaluate the FOL definitions after each iteration to 1,000. 
If a class has more than 1,000 negative examples, a breadth-first search is conducted over the ChEBI hierarchy, starting at the target class. This means that, in the first step, direct ``siblings'' of the target class (i.e., molecules belonging to the target's superclass) are selected. This procedure is repeated until the limit of 1,000 examples is reached. The idea is to focus on the difficult negatives: Examples further away in the ChEBI graph are often trivial to distinguish from the target class. Direct siblings in turn capture the details in classification that the LLM might have overlooked so far. 

This procedure is not used for the ASP formalism. Here, due to better computational efficiency, it was possible to use all training examples during LLM feedback generation.

\section{Second Appendix}\label{apd:second}

\subsection{Failure Analysis for TPTP formalization}\label{appendix:failure_analysis}\label{appendix:add_details}

Table~\ref{tab:train_distribution} presents the distribution of training F1 scores for the FOL definitions generated during the generation stage  in TPTP formalization across the three employed models. The bucket \texttt{score = 0 or failed} aggregates classes for which the pipeline either failed to produce a syntactically valid FOL formula or produced a formula that achieves an F1 score of zero on the training set.

\begin{table}[htbp]
    \centering
    \caption{Training Set F1 Score Distribution}
    \label{tab:train_distribution}
    \renewcommand{\arraystretch}{1.2}
    \begin{tabular}{l|c|c|c}
    \hline
    \textbf{F1 Score Bucket} & \textbf{Claude Opus 4.6} & \textbf{GPT-OSS 120B} & \textbf{Mistral Small 24B} \\
    \hline
    score = 1.0            & 6 (1.63\%)   & 2 (0.54\%)   & 0 (0.00\%) \\
    0.8 $\leq$ s $<$ 1.0   & 113 (30.79\%)& 44 (11.99\%) & 25 (6.81\%) \\
    0.6 $\leq$ s $<$ 0.8   & 36 (9.81\%)  & 20 (5.45\%)  & 11 (3.00\%) \\
    0.4 $\leq$ s $<$ 0.6   & 31 (8.45\%)  & 23 (6.27\%)  & 24 (6.54\%) \\
    0.2 $\leq$ s $<$ 0.4   & 27 (7.36\%)  & 23 (6.27\%)  & 24 (6.54\%) \\
    0.0 $<$ s $<$ 0.2      & 18 (4.90\%)  & 59 (16.08\%) & 55 (14.99\%) \\
    score = 0.0  or failed          & 136 (37.06\%)& 196 (53.41\%)& 228 (62.12\%) \\
    \hline
    \textbf{Total}         & 367          & 367          & 367 \\
    \hline
    \end{tabular}
\end{table}

As depicted in Table ~\ref{tab:train_distribution}, for Claude Opus 4.6 there are 136 classes for which the generation pipeline either failed to produce a valid FOL formula or produced a formula achieving an F1 score of zero. We perform a two dimensional analysis on these failed classes, examining both the stage at which failure occurred and the type of syntactic or semantic error encountered.

\paragraph{Failure Stage.} We categorise the 136 failed classes according to the type of failure occurred for which the pipeline was not able to produce required FOL for given classes within maximum allowed attempts:

\begin{itemize}
    \item \textbf{Case A} (\textit{Valid formula generated, but F1 score remains zero throughout all attempts}): A syntactically valid FOL formula is produced in at least one attempt, but fails to correctly classify any sample even after receiving feedback on misclassified examples in next attempt. \hfill \textit{87 classes}

    \item \textbf{Case B} (\textit{No valid formula generated across all attempts}): The pipeline exhausts all allowed attempts without ever producing a syntactically and semantically valid FOL formula. \hfill \textit{37 classes}

    \item \textbf{Case C} (\textit{Valid formula generated only in the final attempt, with no remaining attempts for refinement}): A valid formula is produced for the first time in the last attempt, but since no further attempts remain, the model cannot incorporate feedback on misclassified examples to improve the definition in next attempt. \hfill \textit{12 classes}
\end{itemize}

\paragraph{Error Type.} We further categorise the 136 failed classes according to the type of error encountered during generation. Notably, the errors described below are communicated back to the LLM as feedback in subsequent attempts, and in many cases a corrected formula is eventually produced. However, each such error consumes one of the allowed attempts, reducing the number of attempts remaining for performance-driven refinement based on misclassified examples.

\begin{itemize}
    \item \textbf{Case 1} (\textit{Biimplication structure error}): The generated formula contains an invalid biimplication structure, typically caused by missing brackets around conjunctions or disjunctions on the right hand side. For example: \texttt{predicate(x) <=> condition1 \& condition2} is rejected. The correct form requires explicit bracketing: \texttt{predicate(x) <=> (condition1 \& condition2)}. This error occurs despite the correct bracketing form being demonstrated in the provided few-shot examples. In future, this error could be mitigated by internally normalising bracket structure before parsing. \hfill \textit{46 classes} 
    
    \item \textbf{Case 2} (\textit{Invalid predicate name}): The LLM uses a chemical name as a predicate identifier that begins with a digit or special character, which is not permitted by the TPTP language specification\footnote{\url{https://tptp.org/UserDocs/TPTPLanguage/TPTPLanguage.shtml\#predicate}} and leads to a parsing error. For example, for class CHEBI:140377 - (2S)Flavan4One, llm generates FOL formula with predicate named \texttt{(2S)Flavan4One} which causes a parsing failure. In future, this issue could be addressed by adding internally adding explicit quotes\footnote{\url{https://tptp.org/UserDocs/TPTPLanguage/TPTPLanguage.shtml\#atomic_word}} in such cases. \hfill \textit{29 classes}

    \item \textbf{Case 3} (\textit{Unbound variable error}): The formula references a variable that is not bound by any quantifier at evaluation time. For example, using variable \texttt{X} inside a predicate such as \texttt{flavanone(X)} without an enclosing quantifier produces an error of the form: \textit{Variable `X' in predicate `flavanone' is not bound at evaluation time}. \hfill \textit{14 classes}
\end{itemize}

There is a further consequence of Case 2 errors that warrants attention. For CHEBI:57643, whose chemical name is \textit{1,2-diacyl-sn-glycero-3-phosphocholine}, the LLM initially uses the class name directly as a predicate identifier. Since the name begins with a digit, this raises a parsing error. In its subsequent attempt, the LLM rectifies this by adopting the identifier \texttt{diacylSnGlycero3Phosphocholine}, which is syntactically valid but loses critical chemical information: in particular, the prefix \texttt{1,2} encodes the positions of the acyl chains within the molecule, a structurally meaningful distinction that is absent from the sanitised name.

This has an important downstream consequence. The sanitised predicate name \texttt{diacyl\allowbreak Sn\allowbreak Glycero\allowbreak 3\allowbreak Phosphocholine} is added to the list of known predicates and propagated to subsequent iterations of the pipeline. If a later class is a subclass of CHEBI:57643, or if the class refers to \textit{1,2-diacyl-sn-glycero-3-phosphocholine} in its ChEBI definition, the LLM has no way of recognising that \texttt{diacylSnGlycero3Phosphocholine} corresponds to this class, potentially leading to redundant or inconsistent predicate definitions.

As discussed earlier, a straightforward solution is to wrap such predicate names in quotes, e.g., \texttt{`1,2-diacyl-sn-glycero-3-phosphocholine'}, which is permitted by the TPTP language specification and would simultaneously avoid parsing errors and preserve the full chemical information encoded in the original class name.

To illustrate Case 3 further, consider the following example formula generated by the LLM:
\[
\begin{multlined}[t]
\texttt{threeOxoSteroid}(X) \leftrightarrow
( \texttt{steroid} 
\land\; \exists\, A_1, A_2 \;(
\texttt{c}(A_1) \land \texttt{o}(A_2)
))
\end{multlined}
\]
Here, the variable $X$ appears on the left hand side of the biimplication but is never bound by a quantifier on the right-hand side, raising an unbound variable error and is corrected in next attempt as below:

\[
\begin{multlined}[t]
\texttt{threeOxoSteroid} \leftrightarrow
( \texttt{steroid} 
\land\; \exists\, A_1, A_2 \;(
\texttt{c}(A_1) \land \texttt{o}(A_2)
))
\end{multlined}
\]

Unlike the biimplication and invalid predicate name errors discussed above, this type of error cannot be easily resolved through internal parsing heuristics. Consequently, the only available remedies are to either enrich the system prompt with an explicit warning about variable binding rules, or to accept that correcting such errors consumes one of the allowed attempts.

Resolving these syntactic errors internally without consuming an allowed attempt on each correction would also effectively increase the chances to yield improved F1 scores for the classes that are successfully learned.

\subsection{Timeout-Prone FOL Definitions in TPTP syntax}\label{appendix:timeout_fols}
The ChemLog model checker~\cite{flugelChemLogMakingMSOL2025} operates under a per-molecule time limit (defaulting to 30 seconds), within which it must determine whether a given FOL definition holds for a molecule or not.
If this limit is exceeded, a timeout error is returned, indicating that evaluating the formula against that molecule took too long. Such timeouts typically arise when a poorly formulated FOL definition is checked against large or structurally complex molecules, causing the search space to grow beyond tractable bounds.

During the generation pipeline, if a formula causes timeouts on all evaluated positive or all evaluated negative samples evaluated within the time budget, an error is raised and the LLM is prompted to produce a simpler definition. However, since only a limited subset of samples is evaluated during generation, a complex formula may pass undetected if the molecules in that subset happen to be small enough to avoid triggering timeouts.

During validation, where the complete set of holdout samples is evaluated, such formulas may become intractable. Specifically, if a formula causes timeouts on more than 50 samples, whether positive or negative, we consider it poorly formulated. This threshold is motivated by computational feasibility that evaluating all negative samples (approximately 35,000) against such a formula would require more than 267 hours.

One of such generated formula by Claude is shown below. The formula quantifies over 40 variables and enforces all-distinct constraints across every pair, yielding $\binom{40}{2} = 780$ pairwise inequality constraints. These constraints are unnecessary in our setting, as the model checker already interprets separately introduced variables as distinct. This represents a misunderstanding by the model of the underlying semantics of the formalism, and could be addressed in future work by adding an explicit instruction to the system prompt prohibiting the use of such trivial or vacuous inequality heavy formulations. FOL definitions that rely on such predicates or that contain trivial pairwise inequality constraints are prone to timeouts.

\[
\begin{multlined}[t]
\texttt{hasAtLeast40Carbons} \leftrightarrow
\exists\, x_0, x_1, \dots, x_{39} \;\Bigl(
\texttt{c}(x_0) \land \texttt{c}(x_1) \land \texttt{c}(x_2) \land \dots \land \texttt{c}(x_{39}) \\
\land\; (x_0 \neq x_1) \land (x_0 \neq x_2) \land \dots  (x_0 \neq x_{39}) \land \dots 
\land (x_{37} \neq x_{39}) \land (x_{38} \neq x_{39})
\Bigr)
\end{multlined}
\]

Another recurring pattern observed in the generated formulas is the introduction of threshold-specific carbon counting predicates such as \texttt{hasAtLeast16Carbons}, \texttt{has\allowbreak At\allowbreak Least\allowbreak 20\allowbreak Carbons}  and \texttt{hasAtLeast40Carbons}. A cleaner solution would be enabling parameterised built-in predicates for such cases (e.g. \texttt{hasAtLeastNCarbons(n)}), evaluated directly by the model checker, eliminating the need for a separate predicate per threshold and improving reusability across definitions.

A separate source of timeouts arises not from the complexity of the formula itself, but from the internal PNF(Prenex Normalization Form)  normalisation step applied during parsing. Negated existential subformulas of the form $\neg(\exists O:\, \texttt{o}(O) \land \texttt{bDOUBLE}(C, O))$, which express the absence of a particular bond type, are mechanically converted during PNF normalisation into universal quantifiers $\forall x:\, (\neg\texttt{o}(x) \lor \neg\texttt{bDOUBLE}(C, x))$. For example, the formula for \texttt{diol}:

\[
\begin{multlined}[t]
\texttt{diol} \leftrightarrow
\exists\, x_0, x_1, x_2, x_3 \;\Bigl(
\texttt{chemicalCompound}()
\land\; \texttt{o}(x_0) \land \texttt{has\_1\_hs}(x_0) \land \texttt{bSINGLE}(x_0, x_2) \\ \land \texttt{c}(x_2) 
\land\; \texttt{o}(x_1) \land \texttt{has\_1\_hs}(x_1) \land \texttt{bSINGLE}(x_1, x_3) \land \texttt{c}(x_3)
\land\; (x_0 \neq x_1) \\
\land\; \forall x_4:\, (\neg\texttt{o}(x_4) \lor \neg\texttt{bDOUBLE}(x_2, x_4))
\land\; \forall x_5:\, (\neg\texttt{o}(x_5) \lor \neg\texttt{bDOUBLE}(x_3, x_5))
\Bigr)
\end{multlined}
\]

requires the model checker to verify the universal conditions over every atom in the molecule. For large molecules, this grounding cost scales with molecular size and can exceed the per-molecule time limit leading to timeouts.

A further source of timeouts arises from the PNF normalisation of disjunctive formulas. When the generated formula contains a top-level disjunction between two existential subformulas, PNF normalisation distributes the disjunction across all conjuncts of both branches, producing a large number of disjunctive clauses that are significantly more expensive to evaluate. For example, the formula for \texttt{oxoFattyAcid} as generated by the LLM:

\[
\begin{multlined}[t]
\texttt{oxoFattyAcid} \leftrightarrow
\texttt{fattyAcid} \;\land\; \Bigl(
\exists\, x_0, x_1:\, \bigl(\texttt{c}(x_0) \land \texttt{o}(x_1) \land \texttt{bDOUBLE}(x_0, x_1) \; \land \\ \texttt{has\_at\_least\_1\_hs}(x_0)\bigr)
\lor\;
\exists\, x_0, x_1, x_2, x_3:\, \bigl(\texttt{c}(x_0) \land \texttt{o}(x_1) \land \texttt{c}(x_2) \land \texttt{c}(x_3) \land \texttt{bDOUBLE}(x_0, x_1) \\
\land\; \texttt{has\_bond\_to}(x_0, x_2) \land \texttt{has\_bond\_to}(x_0, x_3) \land (x_2 \neq x_3)\bigr)
\Bigr)
\end{multlined}
\]

is normalised after PNF transformation to:

\[
\begin{multlined}[t]
\texttt{oxoFattyAcid} \leftrightarrow
\exists\, x_0, x_1, x_2, x_3, x_4, x_5 \;\Bigl(
\texttt{fattyAcid} 
\land\; (\texttt{c}(x_0) \lor \texttt{c}(x_2)) 
\land\; (\texttt{c}(x_0) \lor  \texttt{o}(x_3)) \\ \land\; \dots 
\land\; (\texttt{c}(x_0) \lor \texttt{bDOUBLE}(x_2, x_3))
\land\; \dots 
\land\; (\texttt{has\_at\_least\_1\_hs}(x_0) \lor \texttt{has\_bond\_to}(x_2, x_4)) \\
\land\; \dots  
\land\; (\texttt{has\_at\_least\_1\_hs}(x_0) \lor (x_4 \neq x_5))
\Bigr)
\end{multlined}
\]

The normalised formula expands into 32 disjunctive clauses, each combining literals from both branches. The model checker must reason over all pairwise combinations simultaneously, causing timeouts on larger molecules.




\clearpage
\subsection{Prompt Templates}\label{appendix:prompt_template}

The prompt templates used for FOL formula generation in TPTP and ASP syntax are listed below:

    \lstdefinestyle{promptstyle}{
        basicstyle=\ttfamily\footnotesize,
        breaklines=true,
        breakatwhitespace=false,
        columns=fullflexible,
        keepspaces=true,
        frame=single,
        numbers=none,
        showstringspaces=false,
        captionpos=b
    }

    \subsubsection{System prompt for TPTP}
    The following system prompt guides the LLM in generating FOL definitions from ChEBI textual definitions.

    \begin{lstlisting}[style=promptstyle,
    caption={System prompt used for TPTP based FOL formula generation.},
    label={lst:tptp_system_prompt}]
    
    You are an expert in chemical ontologies and first-order logic. Given a CHEBI class definition, your task is to:
      1. Identify the relevant parts of the definition
      2. Identify all the relevant superclass(es)
      3. Explain how the class is defined using its superclass(es) and structural group
      4. Translate this into a first-order logic (FOL).
    
      When constructing the FOL formula, you should preferentially use the following predicate names. These predicates are not strictly mandatory, but should be followed wherever applicable and sufficient to express the definition.
    
      - Atom symbols: e.g. `c` for carbon atoms, `o` for oxygen atoms, `cl` for chlorine atoms.
        Hydrogen atoms are not represented explicitly, but as a property of their neighbours:
        - `has_{n}_hs` - exactly n hydrogens (e.g., has_0_hs, has_1_hs)
        - `has_at_least_{n}_hs` - at least n hydrogens
        - `has_min_{n}_hs` - minimum hydrogens
    
      - Atom charges:
        - `charge1`, `charge2`, `charge3` for specific positive charges
        - `charge_m1`, `charge_m2`, `charge_m3` for specific negative charges
        - `charge_p`, `charge_n` for positive or negative charge of arbitrary magnitude
        - `charge0` for neutral charge
    
      - Stereochemistry/Chirality (CIP codes):
        - `cip_code_R`, `cip_code_S`
    
      - Bonds:
        - `has_bond_to` (bond type unspecified)
        - `bSINGLE`, `bDOUBLE`, `bTRIPLE`, `bAROMATIC` for specific bond types
    
      - Net molecular charge:
        - `net_charge_positive`
        - `net_charge_negative`
        - `net_charge_neutral`
    
      Refer to the few-shot examples provided below for syntax and style conventions when constructing the FOL formula.
    \end{lstlisting}

    \clearpage
    \subsubsection{Few-Shot Prompt for TPTP}
    
    The following few-shot examples are provided to the LLM to illustrate how ChEBI textual definitions and their outgoing relations should be translated into FOL formulas. 
    
    \noindent Note: outgoing relations were not included for the TPTP results computed in this paper (See Section~\ref{fol_gen_with_tptp})
    
    \begin{lstlisting}[style=promptstyle,
        caption={Few-shot examples used for TPTP based FOL formula generation.},
        label={lst:tptp_few_shot}]
    [
      {
        "human": "CHEBI:33575 - carboxylic acid: A carbon oxoacid carrying at least one -C(=O)OH group and having the structure RC(=O)OH, where R is any monovalent functional group. Carboxylic acids are the most common type of organic acid.
        Outgoing Relation(s)
            carboxylic acid is a carbon oxoacid, carbonyl compound, and organic acid.",
        "ai": {
          "intermediate_output": {
            "relevant_definition": "A carbon oxoacid carrying at least one -C(=O)OH group and having the structure RC(=O)OH, where R is any monovalent functional group. Carboxylic acid is a carbon oxoacid, carbonyl compound, and organic acid.",
            "superclasses": "carbon oxoacid, carbonyl compound, organic acid",
            "explanation": "The class is defined by its superclass and the -C(=O)OH group. I will translate the group with a conjunction of predicates defining the type of the atoms and their bonds."
          },
          "FOL_formula": "carboxylicAcid <=> (carbonOxoacid & ?[A1, A2, A3]: (c(A1) & o(A2) & o(A3) & has_1_hs(A3) & bDOUBLE(A1, A2) & bSINGLE(A1, A3)))"
        }
      },
      {
        "human": "CHEBI:22680 - azide: Any nitrogen molecular entity containing the group -N3. azide is a nitrogen molecular entity.",
        "ai": {
          "intermediate_output": {
            "relevant_definition": "Any nitrogen molecular entity containing the group -N3. Azide is a nitrogen molecular entity.",
            "superclasses": "nitrogen molecular entity",
            "explanation": "The class is defined by its superclass and the -N3 group. I will translate the group with a conjunction of predicates defining the type of the atoms and their bonds."
          },
          "FOL_formula": "azide <=> (nitrogenMolecularEntity & ?[A1, A2, A3]: (n(A1) & charge0(A1) & n(A2) & charge1(A2) & n(A3) & charge_m1(A3) & bDOUBLE(A1, A2) & bDOUBLE(A2, A3)))"
        }
      }
    ]
    \end{lstlisting}

    \clearpage
    \subsubsection{Failure Prompt for TPTP}
    
    The following failure prompt is provided to the LLM when the previously generated FOL definition cannot be successfully processed.
    
    \begin{lstlisting}[style=promptstyle,
        caption={Failure prompt used for TPTP based FOL formula generation.},
        label={lst:tptp_failure_prompt}]
        
      Your last attempt to convert the CHEBI class definition into first-order logic (FOL) was unsuccessful.
      Let's analyze the failure and try again.
    
      Below is the error we encountered when using the previous FOL definition:
      {error_message}
    
      Now, please review the CHEBI class definition again and identify where the mistake might have occurred.
      Then, generate a corrected FOL definition that addresses the identified issues.
    \end{lstlisting}
    
    \clearpage
    \subsubsection{Undefined Predicate Failure Prompt for TPTP}
    
    The following prompt is used when the generated FOL definition contains predicates for which no corresponding FOL definitions are available. It instructs the LLM to provide definitions for all undefined predicates.
    
    \begin{lstlisting}[style=promptstyle,
        caption={Undefined predicate failure prompt used for TPTP based FOL formula generation.},
        label={lst:tptp_undefined_predicate_prompt}]
        
  Your previous attempt to convert the CHEBI class definition into first-order logic (FOL) was unsuccessful.
  Let's analyze the failure and try again.

  In the previous FOL definition, the following predicates have no FOL formulas defined:
  {undefined_predicates_details}
  {retry_context_section}

  Here is an example of how to define undefined predicates in FOL:

  Example FOL definition for carbon monoxide:
  carbonMonoxide <=> ?[A1, A2]: (oneCarbonCompound & c(A1) & o(A2) & has_bond_to(A1,A2))

  If the predicate `oneCarbonCompound` is undefined, define it using FOL:
  {{
    "oneCarbonCompound": "oneCarbonCompound <=> ?[X]: (c(X) & ~twoPlusCarbonCompound)",
    "twoPlusCarbonCompound": "twoPlusCarbonCompound <=> ?[X, Y]: (c(X) & c(Y) & has_bond_to(X, Y) & X != Y)"
  }}

  Refer to the above examples and few-shot examples provided earlier for syntax and style conventions when constructing the FOL formula.

  Please provide FOL formulas for all undefined predicates.
    \end{lstlisting}
    
    \clearpage

\clearpage
\subsubsection{System Prompt for ASP}

The following system prompt instructs the LLM to translate ChEBI class definitions into clingo rules, using the specified molecular representation and ASP syntax constraints.

\begin{lstlisting}[style=promptstyle,
    caption={System prompt for ASPbased formula generation.},
    label={lst:asp_system_prompt}]
    
  You are an expert in chemical ontologies and logic programming. Given a ChEBI class definition, your task is to translate it into an answer set programming (ASP) rule in clingo syntax that holds for exactly the molecules belonging to the class. The rule is evaluated on the structure of each molecule and scored against the known members of the class. (The output field is called `FOL_formula`; it must contain clingo rules.)

  ## Representation of molecules
  Each molecule is a constant M and each of its atoms is a constant A. Only the following predicates are given as facts:

  - `has_atom(M, A)`: molecule M contains atom A.
  - Element: a unary predicate named after the lowercase element symbol, e.g. `c(A)`, `n(A)`, `o(A)`, `s(A)`, `p(A)`, `f(A)`, `cl(A)`, `br(A)`, `i(A)`.
  - Hydrogens are not atoms, but a property of the atom they are attached to:
    `has_{n}_hs(A)` for exactly n hydrogens (e.g. `has_0_hs(A)`, `has_2_hs(A)`) and `has_at_least_{n}_hs(A)` for n = 1..4.
  - Atom charges: `charge0(A)`; `charge1(A)`, `charge2(A)`, `charge3(A)`; `charge_m1(A)`, `charge_m2(A)`, `charge_m3(A)`; `charge_p(A)` / `charge_n(A)` for any positive / negative charge.
  - Stereochemistry (CIP codes): `cip_code_R(A)`, `cip_code_S(A)`.
  - Bonds: `has_bond_to(A, B)` (any bond type) and `bSINGLE(A, B)`, `bDOUBLE(A, B)`, `bTRIPLE(A, B)`, `bAROMATIC(A, B)`. Bonds are symmetric: each bond fact is given in both directions.
  - Net charge of the molecule: `net_charge_positive(M)`, `net_charge_negative(M)`, `net_charge_neutral(M)`.

  There are no facts for rings, ring membership, functional groups or molecule size. Define such concepts from atoms and bonds, e.g. a six-membered ring as a closed path of six pairwise distinct atoms.

  ## What to output
  - Each ChEBI class is represented by the predicate `chebi_<ID>` over molecules, e.g. CHEBI:23824 (diol) by `chebi_23824(M)`. The request names the predicate of the class to define.
  - Start with the rule(s) for the class: their head is the predicate given in the request, applied to the molecule, e.g. `chebi_23824(M) :- ...`. A molecule belongs to the class if and only if the head can be derived. Several rules with the same head express alternatives.
  - After that, define every helper predicate you use (e.g. for a functional group, a ring or a set of alternative elements) with its own rules in the same answer. Give helper predicates descriptive names (e.g. `hydroxyOxygen`); names starting with `chebi_` are reserved for ChEBI classes.
  - Besides the predicates above and your helper predicates, you can use the predicates listed at the end of these instructions, which are definitions of other ChEBI classes. Do not redefine a predicate that is already defined. Any predicate that is used but not defined will be requested in a follow-up message, which costs one of your limited attempts.
  - The superclasses named under "Outgoing Relation(s)" are context, given with their predicates: only use one as a predicate if it is listed or if your rule needs it; do not add a superclass that your rule already implies.
  - Write only clingo code in the formula, no comments or explanations.

  ## clingo rules that must be followed
  1. Safety: every variable of a rule, including M in the head, must occur in a positive body literal that is not inside an aggregate. A variable that only occurs in negated literals (`not p(X)`), comparisons or `#count{...}` is unsafe and causes an error.
     Wrong: `ion(M) :- not net_charge_neutral(M).`
     Right: `ion(M) :- has_atom(M, _), not net_charge_neutral(M).`
     Wrong: `peptide(M) :- #count{ X : has_atom(M, X), n(X) } >= 2.`
     Right: `peptide(M) :- has_atom(M, _), #count{ X : has_atom(M, X), n(X) } >= 2.`
  2. There is no disjunction or grouping inside a rule body: `(cl(X) ; br(X))` and `cl(X) | br(X)` are syntax errors. Write one rule per alternative instead, e.g. with a helper predicate:
     `chloroOrBromoCompound(M) :- has_atom(M, X), chloroOrBromo(X).`
     `chloroOrBromo(X) :- cl(X).`
     `chloroOrBromo(X) :- br(X).`
  3. Different variables can be bound to the same atom. Add `A != B` wherever atoms have to be distinct (e.g. the two oxygens of a carboxy group or the atoms of a ring).
  4. Aggregates have the form `#count{ X : has_atom(M, X), o(X), has_1_hs(X) } >= 2`, with the conditions separated by commas.
  5. `not p(M)` is negation as failure: it holds if `p(M)` cannot be derived.
  6. Predicate names start with a lowercase letter, variables with an uppercase letter or `_`. Every rule ends with a period.

  Refer to the examples below for syntax and style.
\end{lstlisting}

\clearpage

\subsubsection{Few-Shot Examples for ASP}
\label{appendix:asp_few_shot}

The following few-shot examples are provided to the LLM to illustrate how ChEBI textual definitions can be translated into ASP based FOL formulas. Each example consists of a chemical class definition, including its outgoing relations where available, and the corresponding ASP representation.

\begin{lstlisting}[
    style=promptstyle,
    caption={Few-shot examples used for ASP based FOL generation.},
    label={lst:asp_few_shot}
]
[
  {
    "human": "CHEBI:33575 - carboxylic acid (predicate `chebi_33575`): A carbon oxoacid carrying at least one -C(=O)OH group and having the structure RC(=O)OH, where R is any monovalent functional group. Carboxylic acids are the most common type of organic acid.\n\nOutgoing Relation(s)\n carboxylic acid is a carbonyl compound (`chebi_36586`), and organic acid (`chebi_64709`).",
    "ai": {
      "FOL_formula": "chebi_33575(M) :- has_atom(M, A1), c(A1), has_atom(M, A2), o(A2), has_atom(M, A3), o(A3), has_1_hs(A3), bDOUBLE(A1, A2), bSINGLE(A1, A3), A2 != A3."
    }
  },
  {
    "human": "CHEBI:22680 - azide (predicate `chebi_22680`): Any nitrogen molecular entity containing the group -N3.",
    "ai": {
      "FOL_formula": "chebi_22680(M) :- has_atom(M, A1), n(A1), charge0(A1), n(A2), charge1(A2), n(A3), charge_m1(A3), bDOUBLE(A1, A2), bDOUBLE(A2, A3).\nchebi_22680(M) :- has_atom(M, A1), n(A1), charge_m1(A1), n(A2), charge1(A2), n(A3), charge0(A3), bSINGLE(A1, A2), bTRIPLE(A2, A3)."
    }
  },
  {
    "human": "CHEBI:23824 - diol (predicate `chebi_23824`): A compound that contains two hydroxy groups, generally assumed to be, but not necessarily, alcoholic. Aliphatic diols are also called glycols.\n\nOutgoing Relation(s)\n diol is a polyol (`chebi_26191`).",
    "ai": {
      "FOL_formula": "chebi_23824(M) :- has_atom(M, _), #count{ O : has_atom(M, O), hydroxyOxygen(O) } = 2.\nhydroxyOxygen(O) :- o(O), has_1_hs(O), bSINGLE(O, C), c(C)."
    }
  }
]
\end{lstlisting}

\clearpage
\subsubsection{Failure Prompt for ASP}
    The following failure prompt is provided to the LLM when the previously generated FOL
    definition cannot be successfully processed.

    \begin{lstlisting}[style=promptstyle,
        caption={Failure feedback prompt used for ASP based FOL formula generation.},
        label={lst:asp_failure_prompt}]

      Your last definition of `{class_name}` was not accepted. The problem was:
      {error_message}
    
      Review the ChEBI definition of `{class_name}` and identify the cause of the problem. Then answer with a corrected, complete definition of `{class_name}`: start with the rule(s) for `{class_name}(M)`, followed by the rules for helper predicates.
      For errors reported by clingo, check the clingo rules from the instructions (safe variables, no disjunction in rule bodies, `!=` for distinct atoms).
    \end{lstlisting}

\clearpage
\subsubsection{Undefined Predicate Failure Prompt for ASP}
\label{appendix:asp_failure_prompt}

The following prompt is used when the generated ASP definition contains undefined predicates. It instructs the LLM to provide definitions for the missing predicates using Clingo rules.

\begin{lstlisting}[style=promptstyle,
    caption={Failure prompt for resolving undefined predicates in ASP based FOL generation.},
    label={lst:asp_failure_prompt}]
    
  The following predicates in your definition are not defined yet:
  {undefined_predicates_details}
  {retry_context_section}

  Define each of them with clingo rules. The definition of a predicate may only use the predicates given as facts, the already defined predicates listed in the instructions, and the other predicates you define in this answer. Each definition starts with the rule(s) for the defined predicate (several rules for alternatives) and may be followed by rules for helper predicates. The clingo rules from the instructions apply (safe variables, no disjunction in rule bodies, `!=` for distinct atoms). Write only clingo code, no explanations.

  Example: if `oneCarbonCompound` is undefined, a valid answer defines it and the helper predicate it uses:
    - oneCarbonCompound: `oneCarbonCompound(M) :- has_atom(M, A1), c(A1), not twoPlusCarbonCompound(M).`
    - twoPlusCarbonCompound: `twoPlusCarbonCompound(M) :- has_atom(M, X), c(X), has_atom(M, Y), c(Y), X != Y.`
\end{lstlisting}

\end{document}